\pdfoutput=1
\PassOptionsToPackage{monochrome}{xcolor}
\documentclass[pdflatex,sn-mathphys-num]{sn-jnl}
\usepackage{amsmath,amssymb,booktabs,tabularx,xcolor,graphicx}
\hypersetup{pdftitle={AI-resistance of materials science: the ch\^ateau fort in the AI era}}
\newcolumntype{L}{>{\raggedright\arraybackslash}X}
\begin{document}
\title[AI-resistance of materials science]{AI-resistance of materials science: the ch\^ateau fort in the AI era}
\author*[1]{\fnm{Hengwei} \sur{Luan}}\email{luanhengwei6770@163.com}
\author[2,3]{\fnm{Ying} \sur{Li}}\email{liying0928@tsinghua.edu.cn}
\author[1]{\fnm{Hengtong} \sur{Bu}}\email{hengtobu@cityu.edu.hk}

\affil[1]{\orgdiv{Department of Mechanical Engineering},
  \orgname{City University of Hong Kong},
  \orgaddress{\city{Hong Kong}, \postcode{999077}, \country{China}}}
\affil[2]{\orgdiv{Yau Mathematical Sciences Center},
  \orgname{Tsinghua University},
  \orgaddress{\city{Beijing} \postcode{100084}, \country{China}}}
\affil[3]{\orgname{Beijing Institute of Mathematical Sciences and Applications},
  \orgaddress{\city{Beijing} \postcode{101408}, \country{China}}}

\abstract{Artificial intelligence (AI) has achieved remarkable success across multiple academic fields, particularly in mathematics and other abstract disciplines. In experimental sciences such as materials science, however, AI has primarily accelerated screening and candidate proposal rather than resolving general fundamental problems, and its future role remains uncertain. In this work, we introduce the AI-resistance to describe problems in materials science that no known algorithm is guaranteed to solve every instance in polynomial steps, including AI. Although AI could exploit massive computing power, it may nonetheless be insufficient or not cost-effective to solve a broad class of fundamental problems in materials science, whereas experiments are not limited by computational complexity. Then, seven such AI-resistant problems are summarized, including multi-electron interactions, Ising model, atomic cluster optimization, crystal structure prediction, structure reconstruction, polymer conformation, and composition and processing parameters optimization. These problems are across electronic, atomic and macroscopic scales, indicating the wide span of AI-resistance in materials science. Further, the implications of AI-resistance for experiments and AI for materials science are discussed. AI-resistance may function like a ch\^ateau fort and give the experimental sciences lasting significance against the impact of AI.}
\maketitle

\section{Introduction}
Artificial intelligence (AI), and large language models (LLMs) in particular, have made remarkable achievements across multiple domains. In academic research, AI has evolved into a general-purpose tool for scientific discovery, and its successes are significant in abstract disciplines such as mathematics. For example, AI has assisted in solving several open Erd\H{o}s problems~\cite{alphaproofnexus}, and it may have proven the Riemann hypothesis~\cite{riemannclaim} and the $\mathrm{VP}\neq\mathrm{VNP}$ conjecture~\cite{vpnotvnp}. In experimental sciences such as materials science, however, AI has largely assisted with specific discovery tasks rather than resolving fundamental problems. AI has demonstrated its ability to propose materials with promising properties and to assist in developing new materials~\cite{merchant,mattergen}, but it has not yet shown its ability in basic problems such as determining the ground-state energy of multi-electron systems or accurately predicting stable crystal structures for compositionally complex alloys. Therefore, it requires clarification of how far the AI can reach in addressing the problems that underlie materials research. AI can be viewed as a powerful tool with prior knowledge, and can effectively utilize massive computing power and invoke other well-established algorithms if necessary. Would such AI be sufficient to solve materials problems as it does on mathematical problems? What could limit the ability of AI in materials science? Furthermore, would AI undermine the significance of materials experiments?
Here we propose the AI-resistance concept to answer these questions. We first briefly review the computational complexity and introduce the AI-resistance for materials science problems. Then, we summarize seven families of such AI-resistant materials problems. Finally, we discuss the impact of AI-resistance on experiments and AI-driven materials research.

\section{Computational complexity and AI-resistance}
\begin{figure}[!htbp]
\centering
\includegraphics[width=\linewidth]{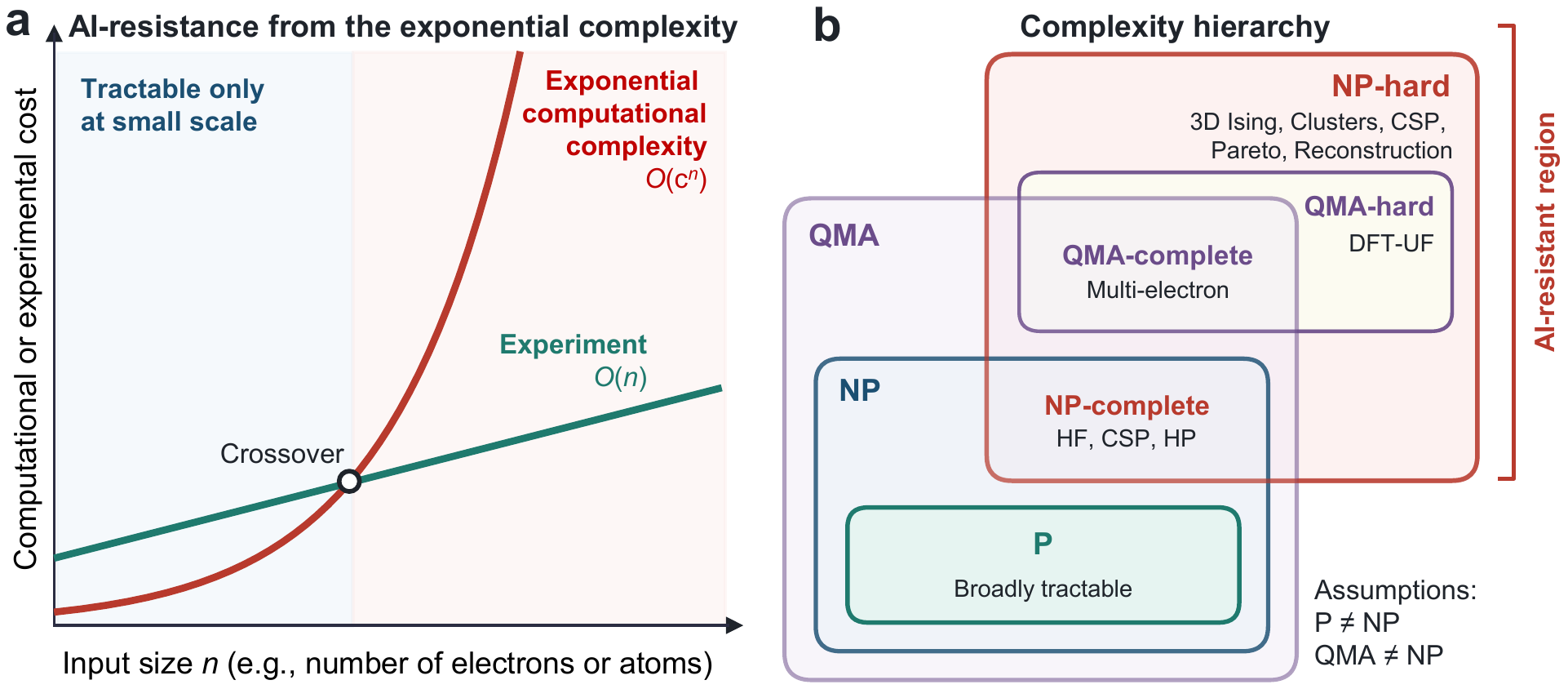}
\caption[Computational scaling and complexity hierarchy]{Computational complexity and AI-resistance in materials science. \textbf{a}, Schematic scaling of exponential computational complexity, \(O(c^n)\), compared with an approximately linear experimental cost, \(O(n)\), as a function of input size \(n\). \textbf{b}, Relationships among the complexity classes under the assumptions that \(\mathrm{P}\ne\mathrm{NP}\) and \(\mathrm{QMA}\ne\mathrm{NP}\) and the position of the typical problems of the seven problem families. 3D Ising: three-dimensional Ising model; Clusters: atomic cluster optimization; CSP: crystal structure prediction; Pareto: multiobjective composition and processing parameters optimization; Reconstruction: structure reconstruction; DFT-UF: density functional theory with universal functional; Multi-electron: multi-electron interactions; HF: Hartree-Fock; HP: hydrophobic-polar lattice model of polymer conformation.}\label{fig:complexity}
\end{figure}

We shall follow the standard computational complexity notation used in computer science. P (polynomial) denotes the class of problems solvable by a deterministic algorithm in polynomial steps, such as \(O(n^k)\) steps for input size \(n\), where \(k\) is a fixed constant and \(O\) is the upper bound of the asymptotic growth (big-O notation). P problems are generally regarded as tractable. In comparison, NP (nondeterministic polynomial) denotes the class of problems whose candidate answer can be verified in polynomial steps. Every problem in P is also in NP, but some NP problems cannot be solved in polynomial steps so far and often require exponential steps, as illustrated in Fig.~\ref{fig:complexity}a. Therefore, the majority of computer scientists believe \(\mathrm{P}\ne\mathrm{NP}\), which indicates that some problems are fundamentally harder to solve than to verify, but this question remains unsolved to date. We assume \(\mathrm{P}\ne\mathrm{NP}\) in the following sections, and the implications if \(\mathrm{P}=\mathrm{NP}\) are briefly discussed later.

A problem is NP-hard if every problem in NP can be reduced to it by a transformation that takes polynomial calculation steps. The problem is further NP-complete if it is both NP-hard and NP~\cite{karp}. Under the \(\mathrm{P}\ne\mathrm{NP}\) assumption, these NP-hard problems could not be solved in polynomial calculation steps for every possible input, and solving some of the NP-hard problems even requires exponential calculation steps in average cases~\cite{arorabarak2009,beame2002resolution}. As for the quantum computer, a quantum analog of NP-complete is denoted as QMA-complete~\cite{kitaev2002classical}, and no polynomial-step algorithm is known for QMA-complete problems even on a quantum computer~\cite{bookatz2014qma}. Figure~\ref{fig:complexity}b summarizes the hierarchy of the complexity classes discussed. The exponential growth in computational cost makes it infeasible to guarantee a correct solution for large input sizes within an acceptable number of computation steps. In some problems in materials science, as summarized in Table~\ref{tab:map}, the input size often scales with the number of electrons or atoms involved, which can be large for a reasonable model of a compositionally or structurally complex material. 

To further illustrate the power of exponential growth of computational complexity, we shall consider finding the ground state of the three-dimensional (3D) Ising model. The ground state of the 3D Ising model in an external field is closely tied to the magnetic properties of materials and is NP-hard in general cases~\cite{barahona,zhang2019spin}. Because each of the \(N\) atomic spins takes two discrete states (\(s_i=\pm 1\)), the number of candidate configurations grows exponentially as \(2^N\). For a system of \(N=100\) atoms, there are \(2^{100}\approx 1.27\times 10^{30}\) configurations, which serves as a simple estimation of the required floating-point operations (FLOP). The actual FLOP could be much higher since it would take more than 1 FLOP to evaluate the energy. For a frontier LLM such as DeepSeek-V4.1-Flash (552 billion backbone parameters with 16 billion active parameters per generated token~\cite{deepseekv41}), generating one token involves roughly \(3.2\times 10^{10}\) FLOP, so finding the ground state of the 100-spin 3D Ising model would require the compute equivalent of roughly \(4.0\times 10^{19}\) generated tokens. This corresponds to \(5.1\times 10^6\) years of continuous computation on a standard 8-GPU NVIDIA H200 inference node with an aggregate peak 16-bit throughput of about \(7.9\times 10^{15}\ \mathrm{FLOP/s}\)~\cite{alam2026scaling}, or approximately \$\(2.4\times 10^{13}\) to \$\(4.8\times 10^{13}\) at the official DeepSeek API output pricing (\$0.60 off-peak to \$1.20 peak per million tokens). In fact, cumulative globally deployed AI compute was about \(2.10\times 10^{22}\ \mathrm{FLOP/s}\) by the end of 2025~\cite{alam2026scaling}, so even dedicating all of this global AI compute to the task would still require about \(1.9\) years to find the ground state. By contrast, in experiments one can prepare a macroscopic magnetic sample containing far more than 100 atoms and directly measure its magnetic properties or probe its magnetic structure (e.g., via neutron scattering~\cite{gao2025spinice,poree2025spinice,yahne2024spinice}), thereby bypassing the exponential computational complexity.

Such high calculation cost is intrinsic to the underlying problem, not merely to a particular algorithm, so even powerful AI cannot overcome it in general. Therefore, these materials problems with NP-hard complexity would exhibit AI-resistance. In short, the exponential computational complexity makes materials science AI-resistant. 

\section[Seven families of AI-resistant materials problems]{Seven families of AI-resistant materials problems}

\begin{figure}[!htbp]
\centering
\includegraphics[width=\linewidth]{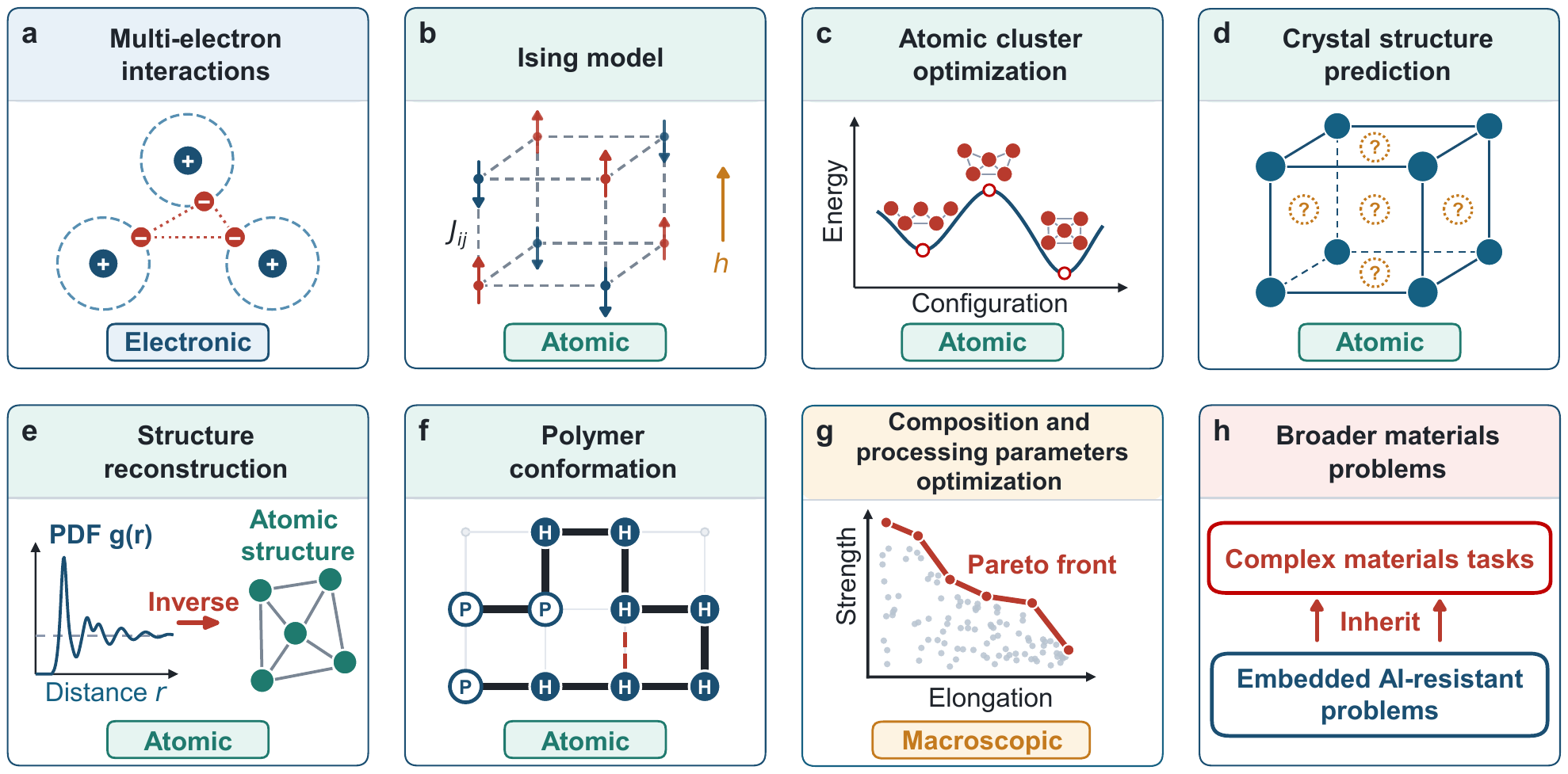}
\caption[Schematic overview of seven AI-resistant materials problems]{Schematic overview of the seven families of AI-resistant materials problems. \textbf{a}, Multi-electron interactions. \textbf{b}, Three-dimensional Ising model. \textbf{c}, Atomic cluster optimization. \textbf{d}, Crystal structure prediction. \textbf{e}, Structure reconstruction. \textbf{f}, Hydrophobic-polar (HP) lattice model. \textbf{g}, Multiobjective composition and processing parameters optimization searching for the Pareto front. \textbf{h}, Broader materials science tasks that embed AI-resistant subproblems inherit AI-resistance.}\label{fig:problems}
\end{figure}

Seven families of AI-resistant materials problems spanning from the electronic to atomic and macroscopic scales are discussed below and summarized in Table~\ref{tab:map} and Fig.~\ref{fig:problems}.

\begin{table}[!htbp]
\caption[Seven families of AI-resistant materials problems]{Seven families of AI-resistant materials problems.}\label{tab:map}
\footnotesize
\begin{tabularx}{\linewidth}{@{}>{\raggedright\arraybackslash}p{.20\linewidth} >{\raggedright\arraybackslash}p{.15\linewidth} l >{\raggedright\arraybackslash}p{.21\linewidth} L@{}}
\toprule
Problem family & Application & Scale & Scaling variable & Complexity\\
\midrule
Multi-electron interactions & Electronic structure & Electronic & Number of electrons / orbitals & QMA-complete / QMA-hard / NP-complete~\cite{ogorman,dft}\\
\addlinespace[3pt]
Ising model & Magnetism, alloy ordering & Atomic & Number of lattice sites & NP-hard~\cite{barahona,zhang2019spin}\\
\addlinespace[3pt]
Atomic cluster optimization & Molecular dynamics & Atomic & Number of atoms & NP-hard~\cite{wille,adib}\\
\addlinespace[3pt]
Crystal structure prediction & Crystal discovery, phases & Atomic & Atoms / candidate sites & NP-complete / NP-hard / Undecidable~\cite{crystal,period}\\
\addlinespace[3pt]
Structure reconstruction & Diffraction, tomography & Atomic & Number of atoms & NP-hard / NP-complete~\cite{billinge2016dgp,saxe1979embeddability,tomo,atomtomo}\\
\addlinespace[3pt]
Polymer conformation & Polymer structure & Atomic & Number of monomers & NP-complete~\cite{fold,squarefold}\\
\addlinespace[3pt]
Composition and processing parameters optimization & Alloy and process design & Macroscopic & Number of elements / parameters / objectives & NP-hard~\cite{serafini,diakonikolas2013approximation,pareto}\\
\botrule
\end{tabularx}
\end{table}

\subsection{Multi-electron interactions}

The microscopic origins of most phenomena of interest in materials science lie in multi-electron interactions. The fundamental task in multi-electron interaction calculation is to determine the ground state of the interacting electrons. For a system with \(N\) electrons and the ions held fixed (adiabatic Born-Oppenheimer approximation), the electronic Hamiltonian is
\[
H=\sum_{i=1}^{N}\left[-\frac{\hbar^2}{2m_e}\nabla_i^2+V_{\mathrm{ion}}(\mathbf r_i)\right]
  +\sum_{i<j}\frac{e^2}{4\pi\varepsilon_0|\mathbf r_i-\mathbf r_j|}.
\]
Here \(\mathbf r_i\) is the position of electron \(i\), \(m_e\) is its mass, \(e\) is the elementary charge, and \(\varepsilon_0\) is the vacuum permittivity. The first sum contains the kinetic energy and the potential energy due to the ions, and the second sum is the Coulomb repulsion between electron pairs. Finding the ground state requires considering both terms.

Direct diagonalization yields the ground-state energy in a finite orbital basis. For \(N\) electrons in \(M\) spin orbitals, the full basis contains \(\binom{M}{N}\) determinants, which grows exponentially when the filling fraction \(N/M\) is held at a fixed value between zero and one~\cite{sherrill1999ci}. Although the number of configurations itself is not a proof of hardness, O'Gorman et al.\ further proved that finding the ground state energy when restricted to a fixed single-particle basis and a fixed number of electrons is QMA-complete~\cite{ogorman}. 

To avoid such high computational cost, two approximation methods have been applied and are discussed below. In the Hartree-Fock method, the multi-electron wavefunction is represented by a single Slater determinant which obeys fermionic antisymmetry. The Hartree-Fock method captures the Coulomb repulsion among electrons and the exchange interaction, but misses electron correlation, which requires combinations of multiple determinants. However, it has been shown that the Hartree-Fock method is NP-complete~\cite{ogorman,dft}. Density functional theory (DFT) is another method widely used in materials calculations, and it takes the electron density as the basic variable rather than the wavefunction. For a given ionic potential, the ground state energy is the minimum of the total energy over admissible densities. The total energy is separated into the contribution from the ionic potential and a universal functional of the density. This functional gives the lowest sum of electronic kinetic energy and electron-electron interaction energy compatible with the density, and it is independent of the ionic potential. The existence of the universal functional has been proven by Hohenberg and Kohn~\cite{hohenbergkohn1964}, and DFT with a universal functional would be in principle exact. However, the universal functional is not easy to compute. For electrons in a spatially varying magnetic field, Schuch and Verstraete showed that computing the exact spin density functional is QMA-hard~\cite{dft}. Practical calculations rely on approximation methods to the exchange-correlation functional such as local density approximation (LDA)~\cite{kohnsham1965} or generalized gradient approximation (GGA)~\cite{pbe1996}, which reduce the computational cost, but sacrifice accuracy. In short, the difficulty lies in the computational cost and therefore cannot be overcome in general by AI.

\subsection{Ising model}
The Ising model is a widely used model to explain ferromagnetism, phase transitions, binary alloys, and spin glasses. The Ising model consists of discrete variables at each lattice site, \(s_i=\pm1\), and the Hamiltonian of the system is \(H=-\sum_{i,j}J_{ij}s_i s_j-\sum_i h_i s_i\), where \(i\) and \(j\) denote different sites, the first sum counts interactions between lattice sites with interaction parameters \(J_{ij}\), and \(h_i\) is the coupling of the external field with \(s_i\) at site \(i\). For ferromagnetism, the sign of \(s_i\) gives the orientation of the local magnetic moment along a chosen axis, and \(h_i\) measures the coupling of that moment to the applied field. For binary alloys, the two values of \(s_i\) denote the two possible elements that can occupy site \(i\), and the model can be used to describe the chemical order~\cite{clusterexp}.

Finding the ground-state configuration of \(s_i\) values is a basic task in the Ising model, as it determines the magnetic property or chemical order. The dimension, coupling term, and external field determine the computational complexity. For the 2D Ising model, the ground state in zero field can be found in polynomial steps, whereas for certain planar antiferromagnetic models with an external field, the problem is NP-hard~\cite{barahona}. The 3D Ising model can be NP-hard even in the absence of an external field~\cite{barahona,zhang2019spin}. These complexity results indicate that the challenges in magnetism lie not only at the electronic scale but also at the atomic scale.

\subsection{Atomic cluster optimization}
Atomic cluster optimization aims to minimize the total energy of a fixed number of atoms, a basic step in molecular dynamics simulations. Such energy minimization is essential for understanding atomic configurations, defects, microstructures, and resulting mechanical and other properties of the materials.

The objective of a simple atomic cluster optimization model with \(N\) atoms is to minimize the total energy \(E=\sum_{i<j}u(\lVert\mathbf r_i-\mathbf r_j\rVert)\), where \(\mathbf r_i\) denotes the position of atom \(i\) and \(u(r)\) is the pairwise interaction potential at distance \(r\)~\cite{adib}. Wille and Vennik first proved that the atomic cluster optimization is NP-hard, although their proof did not consider a physically realistic distance-dependent potential~\cite{wille}. Adib further proved that when atomic positions are restricted to a given set of discrete candidate sites, even for a simple distance-dependent potential
\[
u(r)=\begin{cases}
2, & \text{for } r \le 1, \\
1, & \text{for } r > 1,
\end{cases}
\]
the atomic cluster optimization problem remains NP-hard~\cite{adib}. Consequently, in molecular dynamics simulations, structure optimization generally relies on local relaxation or heuristic sampling to approach low-energy structures, and global optimality cannot be guaranteed.

\subsection{Crystal structure prediction}
Crystal structure prediction is closely related to atomic cluster optimization, but instead of a cluster of irregular, isolated atoms, it involves searching for the ground configuration of an infinitely repeating periodic lattice generated by a unit cell~\cite{uspex}. The unit cell typically contains multiple atomic species in fixed stoichiometry and is charge-neutral. Because the size of the unit cell is unknown in advance, the objective is to optimize the lattice vectors and the atomic positions \(\mathbf{r}_i\) and species \(s_i\) inside the unit cell to minimize the average pairwise energy per atom
\[
E_{\mathrm{cell}}=\frac{1}{2N}\sum_{i=1}^{N}\sum_{j=1}^{N}\sum_{\mathbf{T}}{}' u_{s_i s_j}\!\left(\lVert\mathbf{r}_i-\mathbf{r}_j-\mathbf{T}\rVert\right),
\]
where \(u_{s_i s_j}(r)\) is the pair potential between two atoms of species \(s_i\) and \(s_j\) separated by a distance \(r\), \(N\) is the number of atoms in the unit cell, and \(\mathbf{T}\) runs over all lattice translation vectors of the periodic crystal. The sums over \(i\) and \(j\) run over the atoms of a single reference unit cell, while the sum over \(\mathbf{T}\) collects their interactions with the atoms in all periodic images of that cell, so that the triple sum gives the energy of the infinite crystal assigned to one unit cell. The prime excludes the interaction of an atom with itself at \(i=j\) and \(\mathbf{T}=\mathbf{0}\), the factor \(1/2\) counts each interacting pair only once, and the division by \(N\) yields the average energy per atom.

Although crystal structure prediction has long been considered a difficult problem~\cite{oganov2018csp}, formal complexity proofs have been given only recently. Adamson et al.\ introduced the ion-removal model, which starts from a densely packed, charge-neutral unit cell of discrete candidate sites. Then, the ions are gradually removed to minimize the pairwise potential energy while the charge neutrality is kept~\cite{crystal}. They proved that deciding whether a remaining configuration reaches the ground state energy is NP-complete for a large class of pairwise energy functions~\cite{crystal}. Extending this framework to periodic energy minimization on repeating lattices, Adamson et al.\ further showed that minimizing the average pairwise energy per atom is NP-hard when the unit-cell period is fixed, and becomes undecidable in the general case when the period can grow arbitrarily~\cite{period}. These complexity results explain why practical crystal structure prediction often relies on experimental data and heuristic methods, and why optimality can only be achieved under additional restrictions~\cite{gusev2023optimality}.

\subsection{Structure reconstruction}
Reconstruction of the three-dimensional atomic structure is a fundamental step in understanding material characterization results. Only a few expensive methods, such as 3D atom probe tomography (3D APT), can directly measure atomic coordinates, and in most cases the atomic structure is reconstructed indirectly from the spectrum. Typical methods, such as X-ray diffraction (XRD), synchrotron diffraction, and selected area electron diffraction (SAED), measure the diffraction intensities in reciprocal space, which can be transformed to the pair distribution functions (PDFs) in real space~\cite{billinge2016dgp,liberti2014edg}. Therefore, the structure reconstruction becomes an inverse geometric problem of finding an atomic configuration \(\mathbf{r}_1,\dots,\mathbf{r}_N\in\mathbb{R}^3\) satisfying
\[
\lVert\mathbf{r}_i-\mathbf{r}_j\rVert = d_{ij} \quad \text{for all measured pairs } (i,j),
\]
where \(d_{ij}\) is a set of interatomic distances obtained from the PDF. This problem is known as the Euclidean distance geometry problem. Due to the features of the experimental facilities (e.g., the beam size is much larger than the atomic diameter), the obtained interatomic distances are not specified to the exact atom pairs, and it has been proven that reconstructing the atomic configuration from such unassigned distances is NP-hard in two or more dimensions~\cite{billinge2016dgp}. Even if each measured distance is assigned to a specific atom pair, reconstructing the atomic positions remains strongly NP-hard if the set of distances is incomplete~\cite{saxe1979embeddability,liberti2014edg,kupperschmitt2026saxe} or carries experimental errors~\cite{saxe1979embeddability}.

A similar complexity barrier governs atomic reconstruction from projected electron microscopy images. Gardner et al.\ proved that reconstructing a single-species lattice from exact line sums is solvable in polynomial steps for two projection directions. However, it becomes NP-complete with three or more nonparallel directions~\cite{tomo}, and Chrobak and D{\"u}rr showed that for a two-dimensional lattice with three or more atomic species, the reconstruction from two orthogonal projections is NP-complete~\cite{atomtomo}. Therefore, practical structure reconstruction often relies on crystallographic periodicity or symmetry to narrow the search space, or on iterative refinement methods to obtain a heuristic solution~\cite{yang2021amorphous}.

\subsection{Polymer conformation}
The spatial conformation of polymer chains, including copolymers and proteins, is critical for their mechanical, thermal, and functional properties. Predicting the lowest-energy conformation directly from a monomer sequence is therefore a central problem for polymers. To explore the conformation, Lau and Dill introduced the hydrophobic-polar (HP) lattice model~\cite{laudill1989hp}, in which a chain of \(N\) hydrophobic (H) and polar (P) monomers is embedded on a regular lattice as a self-avoiding walk, where the monomers occupy lattice sites consecutively, and each site holds at most one monomer. The conformational energy is defined as the negative number of nonbonded nearest-neighbor hydrophobic contacts,
\[
E = -\sum_{\substack{|i-j|>1\\ \lVert\mathbf{r}_i-\mathbf{r}_j\rVert=1}} \delta_{s_i,\mathrm{H}}\delta_{s_j,\mathrm{H}},
\]
where \(\mathbf{r}_i\) is the lattice position of monomer \(i\) and \(\delta_{s_i,\mathrm{H}}\) equals \(1\) if monomer \(i\) is hydrophobic and \(0\) otherwise. Finding the ground-state conformation is thus equivalent to maximizing the number of favorable hydrophobic contacts subject to chain connectivity and self-avoiding constraints. This model was at first developed for protein folding and can be extended to other types of polymers.

Even in this minimal model with only two monomer types and short-range contact energies, optimizing the conformation remains computationally difficult. It has been proved that deciding whether the conformation has reached the lowest energy is NP-complete in the two-dimensional square lattice~\cite{squarefold} and three-dimensional cubic lattice~\cite{fold}. Although deep-learning models such as AlphaFold have been a breakthrough in protein structure prediction~\cite{alphafold,abramson2024alphafold3}, they rely on multiple sequence alignments built from existing sequence databases and homologous sequences, and the co-evolutionary information extracted from them, so their ability on orphan proteins that have no close homologs significantly decreases~\cite{wang2022singleseq,xiang2026plm}. In short, NP-completeness still limits protein structure prediction~\cite{xiang2026plm}.

\subsection{Composition and processing parameters optimization}
Compared to the fundamental theories in materials science, composition and processing-parameter optimization is probably the predominant procedure in the industrial development of new materials. For example, a typical metallic material system may have dozens of possible elements and processing parameters to fine-tune. The targets of optimization are usually multiple. For example, a novel structural alloy may require synergistic high strength and elongation, and the alloys on the Pareto front of the strength-elongation plot are desired. The relationship between the composition and processing parameters and the properties is usually complex, and most are non-convex, as discovered in the MoNbTiTa refractory multi-principal element alloys~\cite{moitzi2024tradeoffs} and the Al-Mg-Zn alloys~\cite{mo2026calphad}. In short, the composition and processing parameter optimization aims to find the Pareto front in a high-dimensional, non-convex function space.

However, it has been proven that finding such a Pareto front is NP-hard in typical cases~\cite{serafini} and even verifying whether a single point is on the Pareto front is generally NP-hard~\cite{diakonikolas2013approximation}. Moreover, constructing an approximate Pareto front with a multiplicative guarantee can be NP-hard for general non-convex problems, and there are non-convex multiobjective problems for which no polynomial-step approximation scheme exists~\cite{diakonikolas2013approximation,pareto}. In summary, the composition and processing parameter optimization problem, which is finding the Pareto front of multiple properties, is generally an NP-hard problem. This also partly explains why continuous materials research and development remains indispensable and rewarding. 

It should be noted that problems in materials science often contain multiple subproblems. When a broader problem contains an NP-hard subproblem as a necessary part, the broader problem inherits the complexity of that subproblem, making its computational complexity no lower than that of the subproblem. Consequently, such broader problems also exhibit AI-resistance (Fig.~\ref{fig:problems}h), extending the reach of AI-resistance beyond the seven representative families discussed above.

\section{Implications of AI-resistance}
\subsection{Lasting significance of experiments}
The seven families of problems reviewed above show that computational complexity barriers are widespread in materials science across electronic, atomic, and macroscopic scales. Throughout the history of materials science, researchers have relied primarily on experiments to discover novel materials and improve their properties. Experiments can naturally bypass computational complexity because, regardless of how difficult the underlying problem is, a physical sample subjected to a given synthesis and processing route directly yields its actual microstructure and properties. Moreover, no matter how a candidate material is designed, synthesis and experimental testing remain necessary to realize the material and verify its performance. For both reasons, experiments are likely to retain lasting significance in the era of AI. Therefore, materials science and other experimental disciplines with similarly high complexity will respond differently to AI than abstract disciplines such as mathematics.

Compared with other experimental sciences such as biology, materials science possesses distinct advantages in AI-resistance. For example, biological systems rely primarily on a small set of elements, mainly H, C, O, and N, and generally operate near ambient temperature. In contrast, materials science involves a far larger number of elements and much wider ranges of tunable parameters such as temperature and processing conditions. Moreover, many areas of biology focus on organisms and biomolecules that already exist in nature, which is a comparatively finite problem space. In contrast, materials science focuses on not only existing materials but also infinite novel materials, which makes it much more resistant to brute-force solutions.

\subsection{Balancing cost, accuracy and generality}
Because the intrinsic computational hardness cannot be eliminated in general under \(\mathrm{P}\ne\mathrm{NP}\), practical materials computation and AI-assisted design must balance among three competing demands: the computation cost, solution accuracy, and problem generality. 

The most direct option is to pursue exact solutions, which are computationally expensive as discussed in the 3D Ising model with 100 atoms. This strategy remains workable for smaller systems, such as a unit cell with only a few atoms. A second option is to sacrifice accuracy by simplifying the physical model through approximations or heuristic methods, such as the LDA and GGA approximations in DFT~\cite{kohnsham1965,pbe1996}, local relaxation and sampling in atomic clusters and iterative refinement in structure reconstruction. In many practical tasks, an approximate solution with acceptable error is sufficient. A third option is to sacrifice generality by restricting the model or algorithm to a narrower domain that excludes exponential instances, such as optimizing composition and processing parameters within a small, convex region. Balancing cost, accuracy, and generality helps achieve usable results for real-world materials problems within feasible time and resource budgets.

\subsection{Revisiting AI for materials science}
\begin{figure}[!htbp]
\centering
\includegraphics[width=\linewidth]{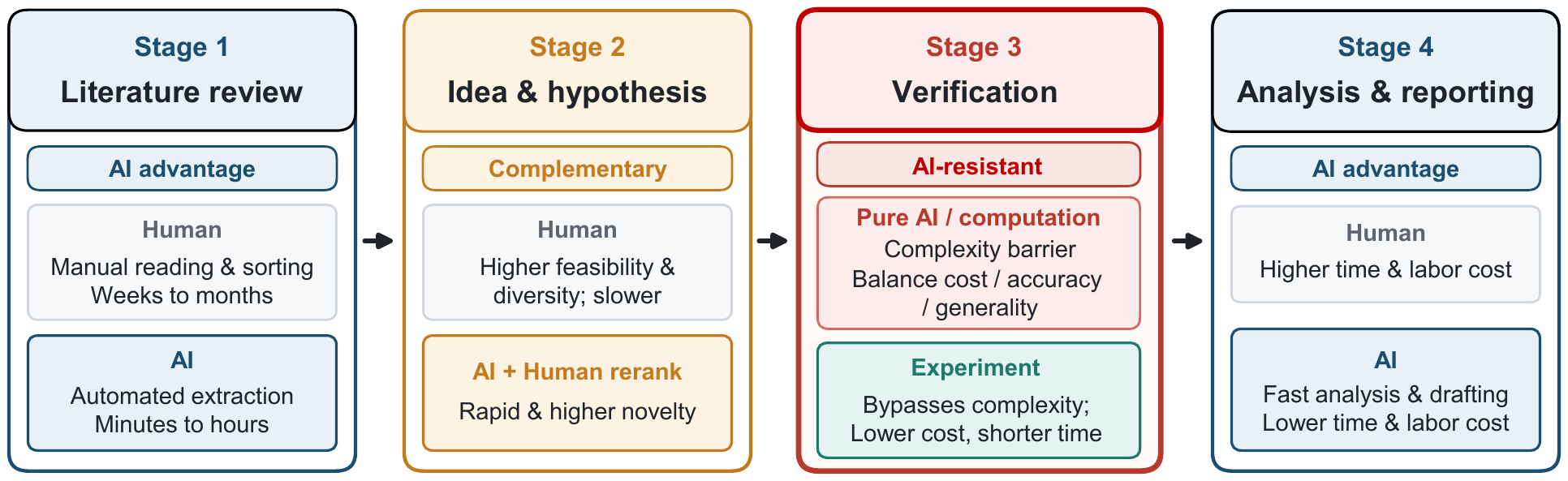}
\caption[Four-stage workflow comparison of human and AI-assisted materials research]{Direct comparison of human and AI-assisted workflows across four sequential stages of materials science research.}\label{fig:workflow}
\end{figure}

Given the AI-resistance of materials science, AI for materials science can be revisited across four sequential stages (Fig.~\ref{fig:workflow}) and compared with conventional workflows in terms of time and cost at each stage. In the first stage, literature review, AI holds an advantage in both speed and cost. Whereas searching, reading, and summarizing hundreds of related academic papers manually often takes weeks or months, LLMs can retrieve relevant studies and summarize structured records of compositions, phases, morphology, and applications in minutes to hours~\cite{dagdelen2024extraction}. In the second stage, generating research ideas and hypotheses, studies indicate that AI and human experts have complementary strengths. In a large-scale blind study involving more than 100 researchers, AI-generated research ideas were rated significantly more novel than expert-written ideas and could be produced rapidly at lower cost, yet they had lower feasibility and diversity~\cite{si2025ideas,doshi2024creativity}. However, when AI-generated ideas were reranked by human experts, they achieved a higher overall rating~\cite{si2025ideas}. In the third stage, experimental or computational verification, the AI-resistance barriers discussed above indicate that if verification requires solving an NP-hard problem, purely computational screening would incur high costs while experimental verification could be cheaper and more feasible. For example, the MIT CRESt embodied AI platform screened more than 900 eight-element electrocatalysts across 3,500 tests and discovered a novel catalyst with a 9.3-fold gain in cost-specific power density over pure palladium~\cite{zhang2025crest}. Excluding one-time hardware capital expenditure, we estimate the direct experimental cost is about \$1 to \$10 per sample, which is cheaper and more accurate than first-principles calculations and direct AI prediction so far. In the fourth stage, data analysis and reporting, AI regains an advantage in terms of time and labor costs~\cite{noy2023productivity}. In summary, AI can accelerate literature review and data reporting, assist with hypothesis generation and experimental planning, while experiments can better handle computationally intensive verification steps. 

Besides, AI-resistance does not guarantee that human researchers are immune to displacement. Although AI cannot solve these NP-hard problems in general, human researchers cannot solve them either. Consequently, even without overcoming intrinsic computational complexity, AI coupled with automated experimentation may still replace human researchers by substantially reducing both research time and cost across the workflow. These AI-resistant problem families still represent high-value frontiers for AI-assisted approximation, surrogate modeling, and experimental guidance within the cost-accuracy-generality trade-off.

To summarize, the key questions and corresponding answers based on this work regarding the role and limits of AI in materials science are listed in Table~\ref{tab:summary}.

\begin{table}[!htbp]
\caption[Key questions and corresponding answers on AI in materials science]{Key questions and corresponding answers on AI in materials science.}\label{tab:summary}
\footnotesize
\begin{tabularx}{\linewidth}{@{}>{\raggedright\arraybackslash}p{.29\linewidth} >{\raggedright\arraybackslash}p{.17\linewidth} L@{}}
\toprule
Question & Answer & Comments\\
\midrule
Will AI replace experiments in materials science? & No & Direct synthesis and measurement can bypass AI-resistance.\\
\addlinespace[3pt]
Will AI accurately predict most properties of materials? & Not likely & Materials science has AI-resistance. Accurate calculations only for small systems or narrow domains.\\
\addlinespace[3pt]
Is embodied AI helpful in materials research? & Yes & Embodied AI can help through fast experiments, bypassing AI-resistance and reducing human labor.\\
\addlinespace[3pt]
Will AI reduce human labor in materials research? & Yes & Accelerates literature review, data analysis, drafting, and reduces routine work when coupled with automated laboratories.\\
\addlinespace[3pt]
Will AI replace human researchers in materials research? & Likely & High complexity limits both AI and human researchers, while AI can do many tasks faster. If coupled with automated experimentation, AI can further replace many routine roles.\\
\addlinespace[3pt]
Will AI replace ``AI for materials science'' researchers? & Likely & AI for materials science is not AI-resistant. AI surpasses human researchers in terms of knowledge, speed and cost.\\
\botrule
\end{tabularx}
\end{table}

\subsection{P and NP}
The above analysis rests on the widely believed, though still unproven, assumption that \(\mathrm{P}\ne\mathrm{NP}\). If \(\mathrm{P}=\mathrm{NP}\) were proven, and practical polynomial-step algorithms were discovered, the implications of the seven problem families discussed in this work would largely invert. Instead of acting as persistent barriers, the NP-complete and NP-hard tasks among them would become prime targets for AI to apply polynomial-step algorithms. 

For instance, efficient solutions to NP-complete electronic-structure approximations such as Hartree-Fock would greatly accelerate first-principles calculations of electronic structure and material properties, and multiobjective composition and processing parameters optimization would allow researchers to map target properties directly to optimal compositions and processing routes, enabling tailored materials by design. Experiments would shift toward industrial production of the computationally designed materials.

\section{Conclusion}
In this work, we introduced the AI-resistance of materials science for problems that, so far, cannot be solved in polynomial steps for all inputs by any known algorithm, including AI. We further discussed seven representative families of AI-resistant problems that span the electronic, atomic, and macroscopic scales, indicating that AI-resistance is widespread in materials science, defending materials science like a ch\^ateau fort in the AI era. Experiments remain indispensable not only for the industrial production of designed materials but also for supplying critical information to mitigate computational bottlenecks. Trade-offs among cost, accuracy, and generality are still required for efficient materials design. Looking ahead, the impact of AI in materials science is therefore unlikely to come from replacing experimental research, but from tightly coupling AI to the entire workflow, reducing time and cost, and empowering researchers.

\backmatter

\bmhead{Acknowledgements}
This work was supported by the Hong Kong JLFS - RGC-Joint Laboratory Funding Scheme (Grant No.\ JLFS/E-102/24) and the National Natural Science Foundation of China/Hong Kong Research Grants Council Joint Research Scheme (Project No.\ N\_CityU151/23). The authors thank Jian Lu for valuable discussions and for proposing the ch\^ateau fort concept.

\renewcommand{\bibfont}{\small}
\setlength{\bibsep}{2pt}
\bibliography{references}
\end{document}